\documentclass{article}

\PassOptionsToPackage{numbers,sort&compress}{natbib}
\usepackage[preprint]{neurips_2025}
\makeatletter\renewcommand{\@notice}{}\makeatother  %

\usepackage[utf8]{inputenc}
\usepackage[T1]{fontenc}
\usepackage{hyperref}
\usepackage{url}
\usepackage{booktabs}
\usepackage{amsfonts}
\usepackage{nicefrac}
\usepackage{microtype}
\usepackage{xcolor}
\usepackage{graphicx}
\usepackage{tikz}

\definecolor{cQMimic}{HTML}{0072B2}       %
\definecolor{cQMimicSmall}{HTML}{56B4E9}  %
\definecolor{cXMimic}{HTML}{E69F00}       %
\definecolor{cBlinkMimic}{HTML}{CC79A7}   %
\definecolor{cInstantTrack}{HTML}{009E73} %
\definecolor{cSuperMimic}{HTML}{D55E00}   %
\colorlet{cOther}{black!42}
\colorlet{cText}{black}
\colorlet{cInk}{black!75}
\colorlet{cAxis}{black!55}
\colorlet{cGrid}{black!12}

\newcommand{\figfont}{\fontsize{8}{9.5}\selectfont}
\newcommand{\figtickfont}{\fontsize{7}{8}\selectfont}

\title{QMimic: Simple and Fast Humanoid\\Motion Tracking with Model-Free\\Off-Policy Reinforcement Learning}

\author{%
  Thomas Bi\textsuperscript{1} \qquad Carmelo Sferrazza\textsuperscript{2} \qquad Raffaello D'Andrea\textsuperscript{1}\\[2pt]
  \textsuperscript{1}Institute for Dynamic Systems and Control, ETH Zurich \qquad \textsuperscript{2}Amazon FAR
}

\begin{document}

\maketitle

\begin{abstract}
A single policy that tracks more than 100,000 humanoid motions can now be trained within minutes on a single GPU. Most existing methods do so by backpropagating through a learned world model or a differentiable simulator. In this report, we show that model-free off-policy reinforcement learning can do the same without a world model or simulator gradients. We present QMimic, which scales up HE-FastSAC, a recent off-policy method, and uses a simplified motion sampler. On the 129,514 motions of BONES-SEED, QMimic learns to track every motion with a simulated Unitree G1 in 10 minutes on one RTX 5090 GPU. Its accuracy is on par with that of MimicNow, a recent world-model-based method. Project page: \url{https://thomasbi.me/qmimic}
\end{abstract}

\begin{figure}[h]
  \centering
  \input{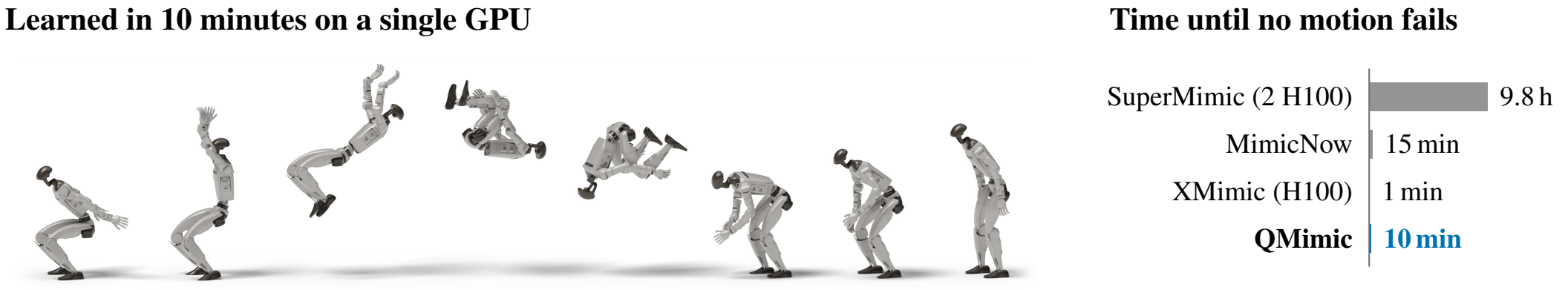}
  \caption{Within 10 minutes of training on a single RTX 5090 GPU, QMimic learns a backflip (left), and the same policy tracks all 129,514 motions of BONES-SEED. Right: the training time until no motion fails, for the other methods as reported by MimicNow and XMimic.}
  \label{fig:teaser}
\end{figure}

\section{Introduction}
\label{sec:intro}

In humanoid motion tracking, a policy learns to follow recorded human motions, such as walking, dancing, or acrobatics. Training one policy for many motions has traditionally relied on large-scale reinforcement learning with PPO~\cite{schulman2017ppo}, with many GPUs and days of training~\cite{luo2026sonic}. SuperMimic~\cite{liao2026supermimic} has changed this with a learned world model, through which gradients can be backpropagated to the policy. In 9.8 hours on two GPUs, it trained a single policy that tracks all 129,514 motions of BONES-SEED~\cite{bones2026seed} (263 hours in total) on a simulated Unitree G1 humanoid without a single failure. MimicNow~\cite{wang2026mimicnow} has since reduced this to 15 minutes on one GPU, and the latest version of XMimic~\cite{bohlinger2026xmimiccode} to about one minute. Others backpropagate through a differentiable simulator instead of a learned world model~\cite{lu2026nablamimic,lu2026nablapo}. All of these recent methods thus train the policy with gradients that are backpropagated through a model of the dynamics.

In parallel, massively parallel model-free off-policy reinforcement learning~\cite{li2023pql,seo2025fasttd3,seo2025fastsac} has also shown wall-clock improvements in training robotic policies compared to on-policy methods. However, these off-policy methods have mostly been applied to locomotion and to tracking individual motions. When a single policy is trained to track many motions, they have not yet matched on-policy methods~\cite{cao2026holosoma}, let alone learned a whole library within minutes.

In this report, we show that model-free off-policy reinforcement learning can also learn a whole motion library within minutes. We present QMimic, which follows a simple recipe. We scale up HE-FastSAC~\cite{bi2027hefastsac}, a recent off-policy method, to more parallel environments, a larger replay buffer, and larger networks. We also simplify the motion sampler that existing methods use to practice difficult motions more often~\cite{wang2026mimicnow,lu2026nablapo,li2026blinkmimic2}. There is no world model, and no gradient passes through the simulator. QMimic learns to track all 129,514 motions of BONES-SEED in 10 minutes on a single GPU (Fig.~\ref{fig:teaser}), and its accuracy is on par with that of MimicNow.

\section{QMimic}
\label{sec:qmimic}

QMimic trains a single policy to track all 129,514 motions. Training is a single loop, in which the simulator produces transitions, the replay buffer stores them, and the actor and the critic learn from them. We first describe the task, then the learner, and finally the motion sampler.

\subsection{The Task}
\label{sec:task}

We train on the same task as existing methods~\cite{liao2026supermimic,li2026blinkmimic2,lu2026nablapo,wang2026mimicnow,bohlinger2026xmimiccode}. A simulated Unitree G1 learns to track the 129,514 motions that SuperMimic selected from BONES-SEED~\cite{bones2026seed}, with mostly the same observations, rewards, and domain randomization. In every training episode, a robot starts somewhere in a motion and follows it until the motion ends or the robot falls. The policy sees the last states of the robot and the next frames of the reference motion, and outputs targets for the joints, which a PD controller tracks. Our implementation builds on that of XMimic~\cite{bohlinger2026xmimic}, with NablaEngine~\cite{lu2026nablaengine} as the simulator and the penalty of MimicNow for legs that come too close to each other (Appendix~\ref{app:hparams}).

\subsection{The Off-Policy Learner}
\label{sec:learner}

The base of our learner is HE-FastSAC~\cite{bi2027hefastsac}, which builds on FastSAC~\cite{seo2025fastsac} (a variant of SAC~\cite{haarnoja2018sac} for massively parallel simulation) and trains under multiple training objectives simultaneously. Specifically, HE-FastSAC splits the parallel environments into nine groups, each with its own target entropy and discount factor, and trains a single actor and critic, conditioned on these two values, for all groups. Every sampled transition is relabeled to a random group, such that each group learns from the experience collected by all groups. For evaluation, we deploy the policy of one group (Appendix~\ref{app:hparams}). We refer the reader to the original paper~\cite{bi2027hefastsac} for the full details. On top of HE-FastSAC, we employ a few techniques for minor gains in speed and accuracy, and, more importantly, we scale up HE-FastSAC, which leads to the majority of the improvement.

\paragraph{Scaling up HE-FastSAC}
A library of this size contains far more variety than the tasks HE-FastSAC was developed on. We therefore scale up its key components. We increase the number of parallel environments from 4,096 to 32,768, such that the robots practice eight times as many motions at once, and the replay buffer from 4M to 32M transitions. We also give the networks more capacity, with four instead of three layers and a first layer of 3,072 instead of 1,024 units in the critic and 2,048 instead of 512 units in the actor. The number of gradient updates per iteration and the batch size stay the same. QMimic still trains on a single GPU, since we store each transition compactly and keep the replay buffer in host memory.

\paragraph{Bag of Tricks}
The critic, which is only needed during training, also sees the reference up to 4 seconds ahead and how much time is left in the motion, since the reward that a robot can still collect depends on what comes next. The observations of the policy remain unchanged. We optimize the hidden layers with Muon~\cite{jordan2024muon} instead of AdamW~\cite{loshchilov2019adamw}, draw a quarter of every batch from the most recent transitions~\cite{wang2019ere}, and decay the learning rates along a cosine~\cite{loshchilov2017sgdr}. We deploy a moving average of the policy's weights, as is common in recent methods~\cite{dao2026instanttrack,chen2026blinkmimic,bohlinger2026xmimic}. To make every update faster, we build the robot's left-right symmetry into the networks~\cite{bohlinger2026xmimiccode}, use RMSNorm~\cite{zhang2019rmsnorm} instead of layer normalization~\cite{ba2016layernorm}, and compute in bfloat16.

\subsection{The Motion Sampler}
\label{sec:sampler}

Most motions are learned within the first few minutes. After that, the policy only fails on about one in a thousand, and if every motion is practiced equally often, these few are rarely seen. Existing methods therefore practice difficult motions more often~\cite{wang2026mimicnow,lu2026nablapo,li2026blinkmimic2}. MimicNow, for example, finds them by playing the whole library in its world model and then selects among them with Thompson sampling. We simplify this. QMimic has no world model, but the simulator is fast enough to play the whole library directly. Every 2,500 iterations, the current policy plays all 129,514 motions once in the simulator, which takes about 23 seconds. From this self-test and from the falls during training, the sampler chooses the motions as follows (Appendix~\ref{app:sampler}):
\begin{itemize}
  \setlength{\itemsep}{1pt}\setlength{\parskip}{0pt}
  \item A motion in which a robot has just fallen, in training or in the self-test, is practiced more often for the next few hundred iterations.
  \item Half of all other episodes are distributed by how poorly the policy tracked each motion in the last self-test.
  \item The other half go to all motions in turn, such that none of them is forgotten.
\end{itemize}

\section{Results}
\label{sec:results}

We train QMimic with ten random seeds. All of its training times refer to one RTX 5090 GPU and count from the start of the program, including the start-up (with cached compilation) and the self-tests. As in MimicNow~\cite{wang2026mimicnow}, every method is scored in its own evaluation, which for QMimic is the self-test (see Appendix~\ref{app:eval} for an independent evaluation in a different simulator). A motion counts as failed if the height or the tilt of the robot strays too far from the reference. The normalized return is the sum of the rewards over a motion divided by its maximum, such that perfect tracking scores 1.

\paragraph{How Long Does It Take?}
Within 10 minutes, every one of the ten seeds passes a self-test without a single failed motion. With longer training, the policies follow the motions more and more closely. Now and then, a few motions fail again.

\begin{figure}[t]
  \centering
  \input{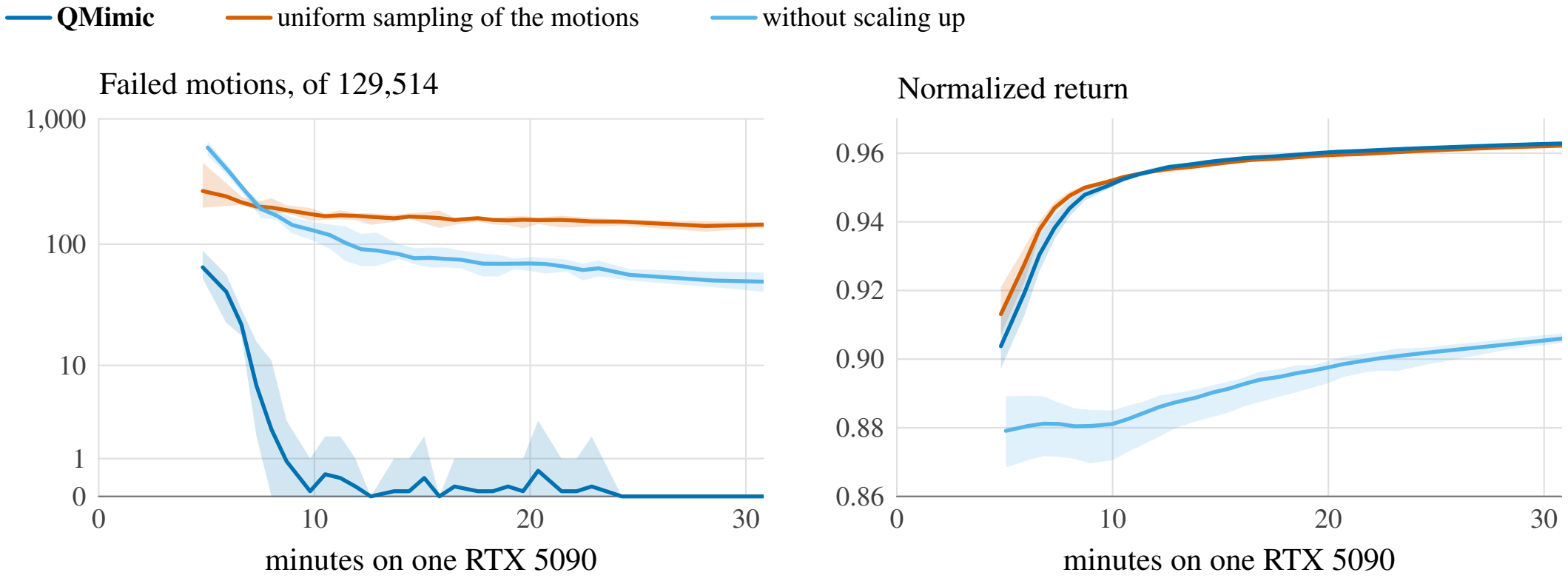}
  \caption{What scaling up and the motion sampler contribute. Mean and range over the seeds.}
  \label{fig:ablation}
\end{figure}

\paragraph{What Does It Take?}
The two main ingredients of QMimic are the scaled-up learner and the motion sampler. To see what each of them contributes, we train QMimic once with uniform sampling and once with the learner at the published sizes of HE-FastSAC (Fig.~\ref{fig:ablation}). With uniform sampling, every motion is practiced equally often. The return is nearly the same, but about 140 motions still fail after 30 minutes. The learner masters 99.9\% of the library without any help, and the sampler takes care of the last few motions. Without scaling up, QMimic runs more than three times as many iterations per second, but learns far less from each. Its return stays much lower, and about 50 motions still fail after 30 minutes. Scaling up thus makes the policy accurate, and the sampler makes it complete.

\begin{figure}[t]
  \centering
  \input{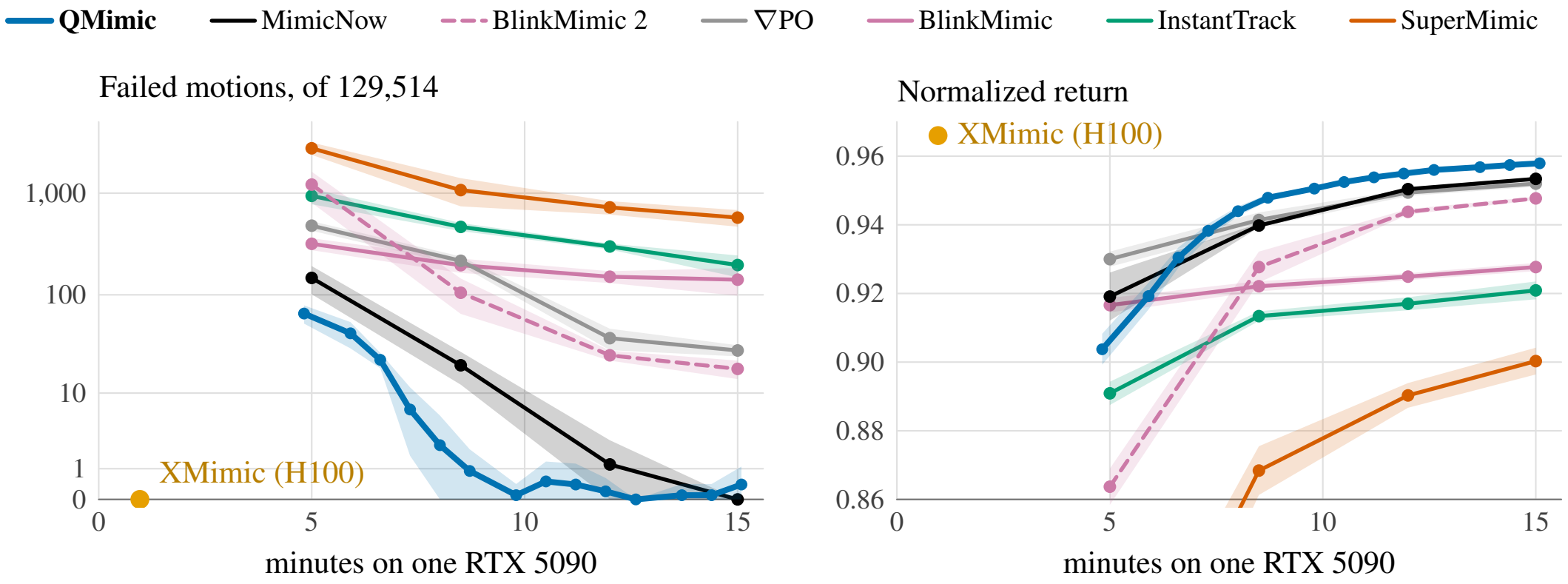}
  \caption{The first 15 minutes of training on one RTX 5090 GPU, mean and standard deviation over the seeds. The curves of the other methods are those reported by MimicNow~\cite{wang2026mimicnow}. XMimic trains for 58 seconds on an H100 GPU~\cite{bohlinger2026xmimiccode}.}
  \label{fig:compare}
\end{figure}

\begin{table}[t]
  \caption{Methods that train a single policy to track all 129,514 motions without a failure, on one RTX 5090 GPU unless noted. The numbers of the other methods are those reported by MimicNow~\cite{wang2026mimicnow} and the authors of XMimic~\cite{bohlinger2026xmimiccode}.}
  \label{tab:compare}
  \centering
  \small
  \begin{tabular}{@{}llll@{}}
\toprule
Method & Policy gradient through & Time to 0 failures & Return after 15\,min \\
\midrule
SuperMimic~\cite{liao2026supermimic} & world model & 9.8\,h (2 $\times$ H100) & 0.896 \\
MimicNow~\cite{wang2026mimicnow} & world model & 15\,min & 0.954 \\
XMimic~\cite{bohlinger2026xmimiccode} & world model & 1\,min (H100) & 0.966 (1\,min) \\
\textbf{QMimic} & critic & 10\,min & 0.958 \\
\bottomrule
\end{tabular}

\end{table}

\paragraph{How Does It Compare?}
Fig.~\ref{fig:compare} compares QMimic with MimicNow~\cite{wang2026mimicnow} and the methods that it evaluates on the same motions and GPU: SuperMimic~\cite{liao2026supermimic}, InstantTrack~\cite{dao2026instanttrack}, BlinkMimic~\cite{chen2026blinkmimic}, BlinkMimic~2~\cite{li2026blinkmimic2}, and $\nabla$PO~\cite{lu2026nablapo}. All of them use a world model or simulator gradients. Of these, only MimicNow also gets the failed motions down to zero within 15 minutes, and QMimic reaches a slightly higher return in the same time. SuperMimic also reaches zero, but needs 9.8 hours on two GPUs (Table~\ref{tab:compare}). The latest version of XMimic~\cite{bohlinger2026xmimiccode} is the fastest by far and reaches a higher return. It gets there with a world model, custom GPU kernels, and many further optimizations. QMimic stays simpler, with a single off-policy learner and a simple motion sampler.

\section{Conclusion}
\label{sec:conclusion}

QMimic shows that learning a whole library of human motions in minutes does not require a model of the dynamics. An existing off-policy method, scaled up, and a simplified motion sampler are enough to track all 129,514 motions of BONES-SEED within 10 minutes on a single GPU, with an accuracy on par with that of MimicNow.

QMimic uses the simulator only as a source of transitions. It has no world model, whose errors the policy may exploit, and it needs no simulator gradients, which can be biased or of high variance when contacts are involved~\cite{suh2022diffsim}. We therefore expect that QMimic extends to rough terrain or to interactions with objects without changes to the learner. The same recipe should also carry over to other tasks with dynamics that are hard to learn or to differentiate, such as contact-rich dexterous manipulation. So far, all of our results are from simulation, and how well the policy transfers to the real robot remains to be tested.

\section*{Acknowledgments}

This work uses Motion Data by Bones Studio (\url{https://bones.studio/}).

\bibliographystyle{unsrtnat}
\bibliography{references}

\clearpage
\appendix

\section{Hyperparameters}
\label{app:hparams}

\begin{table}[h]
  \centering
  \caption{Hyperparameters of QMimic. $\tau_{\max}$ is a joint's maximum torque and $k_p$ the proportional gain of its PD controller.}
  \label{tab:hparams}
  \small
  \begin{tabular}{@{}p{0.42\linewidth}p{0.54\linewidth}@{}}
\toprule
\multicolumn{2}{@{}l}{\textbf{Training}} \\
parallel environments & 32,768 \\
training iterations & 50,000 \\
gradient updates per iteration & 8 \\
batch size & 8,192 \\
warm-up before the first update & 100 iterations \\
mixed precision & matrix products and hidden activations in bfloat16 \\
\midrule
\multicolumn{2}{@{}l}{\textbf{Task}} \\
cost of a fall & 3 (a step earns at most 0.1) \\
cost of close legs & 0.5 of the largest reward of a step \\
end of training episodes & 80\% of the failure limits \\
friction of the robot & 0.3 to 1.2 \\
\midrule
\multicolumn{2}{@{}l}{\textbf{Motions}} \\
self-test & every 2,500 iterations \\
additional episodes after a fall & 0.1 per iteration, halved every 250 iterations \\
\midrule
\multicolumn{2}{@{}l}{\textbf{Replay}} \\
capacity, all environments & 33,554,432 \\
storage & compact, float16, in host memory \\
recency replay & 0.25 of each batch from the last 64 steps \\
$n$-step return & 3 \\
\midrule
\multicolumn{2}{@{}l}{\textbf{Groups}} \\
target entropies & $\{0.25\,|A|, 0, -|A|\}$ \\
discount factors & $\{0.97, 0.99, 0.995\}$ \\
deployed group & target entropy $-|A|$, discount 0.99 \\
\midrule
\multicolumn{2}{@{}l}{\textbf{Actor}} \\
hidden layers & [2048, 1024, 512, 256], SiLU, RMSNorm, symmetric \\
action bound & $\pm1.5\,\tau_{\max}/k_p$ around the reference \\
log-standard-deviation bounds & $[-5, 0]$ \\
noise repeat (Zeta exponent, maximum) & 2, 16 \\
policy delay & 2 \\
deployed policy & moving average over the last 7.7\% of the training so far \\
\midrule
\multicolumn{2}{@{}l}{\textbf{Critic}} \\
hidden layers & 2 $\times$ [3072, 1536, 768, 384], SiLU, RMSNorm, symmetric \\
value distribution & categorical, 101 atoms on $[-5, 5]$ \\
reference ahead & 0.5, 1, 2, 4\,s, and the time left \\
target smoothing coefficient $\tau$ & 0.05 \\
reward normalization & running, one per discount factor \\
\midrule
\multicolumn{2}{@{}l}{\textbf{Optimization}} \\
optimizer (actor and critic) & Muon (learning rate 0.02, momentum 0.95, 5 Newton--Schulz steps) for all weight matrices but the output layers, AdamW otherwise \\
AdamW learning rate (actor, critic, $\alpha$) & $3\times10^{-4}$ \\
AdamW momentum $(\beta_1, \beta_2)$ & $(0.9, 0.95)$ \\
weight decay & $10^{-3}$ (actor, critic), $10^{-2}$ ($\alpha$) \\
gradient clipping & norm 1 \\
learning-rate schedule & cosine, $\times1$ to $\times0.1$ over 50,000 iterations (actor, critic) \\
initial temperature $\alpha$ & 0.01 \\
\bottomrule
\end{tabular}

\end{table}

\section{The Motion Sampler}
\label{app:sampler}

Let $t_i$ be the number of iterations since a robot last fell in motion $i$, in training or in the self-test. The motion then receives $0.1 \cdot 2^{-t_i/250}$ additional episodes per iteration, which amounts to 36 episodes per fall. Of all other episodes, half go to the motions in turn. The other half are drawn with a probability proportional to $(l_i\,e_i)^2$, where $l_i$ is the share of the return that the policy lost on motion $i$ in the last self-test, and $e_i$ is its largest error in height or tilt as a share of the failure limit. Of the episodes that are not started in turn, half begin at the start of the motion and half in the last two seconds before the fall or the largest error. A motion and its mirror image count as one, and motions of more than 30 seconds are split into overlapping pieces.

\section{Evaluation}
\label{app:eval}

A motion fails if the height of the robot's root is more than 25\,cm off the reference or if the vertical component of its up axis differs by more than 0.8.

As in MimicNow~\cite{wang2026mimicnow}, every method is scored in its own evaluation, with its own robot model. For QMimic, this is the self-test, in which the robot can collide with itself and starts from the unchanged first pose of every motion. For the curves, we evaluate every 500 iterations. The two ablations of Fig.~\ref{fig:ablation} have five seeds each. Without scaling up, QMimic trains for 180,000 iterations, which take as long as the usual 50,000. The numbers of the other methods are those reported by MimicNow, where we read the curves from Fig.~5, and by the authors of XMimic~\cite{bohlinger2026xmimiccode}. The time to 0 failures is the time by which all runs of a method have reached it.

In the evaluation of $\nabla$PO~\cite{lu2026nablapo}, which uses a different simulator (MuJoCo Warp), the return is about 0.003 lower (Table~\ref{tab:independent}).

\begin{table}[h]
  \caption{QMimic in the evaluation of $\nabla$PO, ten seeds.}
  \label{tab:independent}
  \centering
  \small
  \begin{tabular}{@{}rrrrr@{}}
\toprule
Iterations & Minutes & \shortstack[r]{Seeds without\\a failed motion} & \shortstack[r]{Most failed\\motions of a seed} & Return \\
\midrule
5,500 & 9.8 & 7 of 10 & 3 & 0.948 \\
7,500 & 12.6 & 10 of 10 & 0 & 0.953 \\
10,000 & 16.5 & 8 of 10 & 1 & 0.956 \\
14,000 & 22.9 & 10 of 10 & 0 & 0.958 \\
25,000 & 39.8 & 10 of 10 & 0 & 0.961 \\
50,000 & 78.5 & 9 of 10 & 2 & 0.964 \\
\bottomrule
\end{tabular}

\end{table}

\end{document}